\documentclass[conference]{IEEEtran}
\usepackage{cite}
\usepackage{amsmath,amssymb}
\usepackage{graphicx}
\usepackage{booktabs}
\usepackage{xcolor}
\usepackage[colorlinks,urlcolor=blue,linkcolor=blue,citecolor=blue]{hyperref}

\newcommand{\feat}[1]{\texttt{#1}}

\begin{document}

\title{A Rank-Level Attribution Analysis for Log-Prob-Based Hallucination Detection}

\author{\IEEEauthorblockN{Zohaib Ehtesham}
\IEEEauthorblockA{Brunel University of London\\
Uxbridge, United Kingdom\\
Zohaib.Ehtesham2@brunel.ac.uk\\
(Corresponding author)}
\and
\IEEEauthorblockN{Tatiana Kalganova}
\IEEEauthorblockA{Brunel University of London\\
Uxbridge, United Kingdom\\
Tatiana.Kalganova@brunel.ac.uk}
\and
\IEEEauthorblockN{Nikolaos Boulgouris}
\IEEEauthorblockA{Brunel University of London\\
Uxbridge, United Kingdom\\
Nikolaos.Boulgouris@brunel.ac.uk}}

\maketitle

\begin{abstract}
Log-probability hallucination detectors take a model's top-$k$ token
log-probabilities as input, but which values they rely on is unknown.
We introduce a gap vector of differences between consecutive ranks and
study a recurrent detector that receives the top-20 distribution of
Llama~3.1~8B~Instruct both as log-probabilities and as gaps. Across five
seeds and six hallucination types, gradient-based attribution favours
the gaps, whereas test-time permutation favours the log-probabilities
below rank 1. A shuffle that preserves their overall level costs almost
nothing, so both measures then favour the gaps. The top-1/top-2 margin,
a common confidence measure, receives little weight, and other inputs
almost determine it.
\end{abstract}


\section{Introduction}

Large Language Models (LLMs) sometimes produce fluent text that is
unsupported by the facts or contradicts them. This behaviour is usually
called hallucination~\cite{huang2025survey}. Apart from methods that
check a response against retrieved evidence~\cite{fava2024}, detectors
fall into three broad families. Sampling-based methods measure the
consistency of several
responses~\cite{manakul2023selfcheckgpt,farquhar2024semantic}, which
multiplies the cost of inference. Internal-state methods probe the
model's hidden activations~\cite{azaria2023saplma}. A third family uses only the token
log-probabilities that the model produces while scoring a text. Some of
these methods summarise them into response-level statistics such as the
minimum or mean token probability~\cite{quevedo2024}.
HALT~\cite{shapiro2026halt} and the method of Bar-Shalom et
al.~\cite{barshalom2025losnet} instead pass the top-$k$
log-probabilities or probabilities at every token to a learned sequence
model.

Which part of the top-$k$ distribution such a detector uses has
received little attention. Common confidence measures for a single
prediction include the probability of the selected token, the entropy
of the distribution and the margin between the two most probable
outcomes~\cite{scheffer2001margin,fomicheva2020unsupervised,varshney2023stitch}.
Shapiro et al.~\cite{shapiro2026halt} report a
Gradient$\times$Input analysis of HALT in which several mid-rank
log-probabilities receive more attribution than the top-1 value. They
conclude that the shape of the alternative distribution carries more
signal than the confidence of the selected token alone. Their analysis
does not identify which part of that shape is responsible, and it
relies on a single attribution method.

This paper addresses that question. We introduce the \emph{gap
vector}, the 19 differences between the log-probabilities of
consecutive ranks, as an input encoding for such detectors. The margin
between the top two candidates is one such difference. The gap vector
extends it to the whole top-20 distribution and describes the shape of
the distribution directly. Existing detectors instead receive raw
log-probabilities, probabilities or aggregate
statistics~\cite{quevedo2024,shapiro2026halt,barshalom2025losnet}.

We train two recurrent classifiers on sentences from the FAVA
dataset~\cite{fava2024}. One predicts whether a sentence contains a
hallucination. The other has a separate output, or \emph{head}, for
each of six hallucination types. Their 45-feature input contains both
the raw top-20 log-probabilities and the gap vector. A raw value
$\ell_k$ describes how probable the $k$-th candidate is, and a gap
describes how sharply probability falls from one rank to the next.
Because each raw value and each gap belongs to a rank position, their
importance forms a profile over rank depth. We estimate this profile
with gradient-based attribution (input gradients and SHAP, SHapley
Additive exPlanations~\cite{lundberg2017shap}) and with test-time
permutation of feature groups, across five training seeds. The gaps are
a fixed linear transformation of the raw values, so the two encodings
carry exactly the same information. Since neither encoding is more informative, any difference
in their importance shows how the trained model uses its inputs.

We make two contributions. The first is the gap vector as an input encoding
for analysis. It matches the accuracy of the raw encoding
(Section~\ref{sec:redundancy}) and makes the shape of the distribution
an explicit input. Supplying both encodings lets us separate how the
detector uses the level of the distribution from how it uses its shape. The second is an
analysis of which ranks the detector relies on, with three findings:
\begin{itemize}
\item \textbf{The two measures seem to disagree on gaps versus raw
values, but the disagreement comes from how shuffling disturbs the
input.} Gradient-based attribution ranks most gaps above the raw
log-probabilities below rank 1. Yet shuffling those raw values lowers
AUC more than shuffling the gaps. At each token position the raw values
rise and fall together, so shuffling them mostly moves the whole block
up or down. This contradicts other inputs such as $\ell_1$ and AvgLogP.
If the shuffled values are shifted back to the position's original
average, the drop almost vanishes (0.0007 AUC), and permutation then
also ranks the gaps first (Sections~\ref{sec:gapsraw}, \ref{sec:perm}
and~\ref{sec:reading}). Which ranks a detector appears to use therefore
depends on how its inputs are perturbed.
\item \textbf{The top-1 log-probability outranks the top-1/top-2
margin under every measure.} On every head and seed, $\ell_1$ ranks
above the margin $g_1$ under SHAP. Shuffling $\ell_1$ reduces AUC by
0.006 to 0.008, whereas shuffling $g_1$ never costs more than 0.001
(Section~\ref{sec:margin}). The margin is a standard measure of a
model's confidence, yet the detector gives little weight to whether the
scoring model was torn between its two best candidates. The margin is
informative on its own, but the other inputs almost determine it
($R^2 = 0.99$), which may explain the low weight.
\item \textbf{Hallucination types differ in how they use the gaps.}
The subjective head weights the gaps between ranks 8 and 14 almost as
heavily as those near the top of the distribution. The unverifiable
head ranks the gaps higher at every depth. Shuffling the gaps hurts
these two heads most (Section~\ref{sec:depth}). Whether this means that
these types leave their trace further down the distribution needs
further work, for example retraining on truncated distributions.
\end{itemize}
These results help in three ways. For explaining a detector, they show
that a plain permutation test can reverse the conclusions of
gradient-based attribution, and how preserving the level of correlated
inputs avoids this. For detector design, they show which raw values and
gaps the trained model relies on: the top-1 log-probability and the
first few gaps, but not the margin. For single predictions, the worked example
(Section~\ref{sec:data}) shows how the evidence spreads over a
sentence. All results concern a single scoring model. HALT detectors
transfer poorly between models~\cite{shapiro2026halt}, so our profile
may differ for other models.

\section{Related Work}
\label{sec:related}

\subsection{Log-Probability Features for Hallucination Detection}

Quevedo et al.~\cite{quevedo2024} classify responses using four
aggregate token-probability statistics. HALT~\cite{shapiro2026halt}
treats the top-20 log-probabilities at each step, together with five
engineered uncertainty features, as a multivariate time series and
processes it with a bidirectional GRU. Bar-Shalom et
al.~\cite{barshalom2025losnet} retain a larger part of the output
distribution at each step and use a transformer. These methods receive
raw log-probabilities, probabilities or statistics derived from them.
Some use single differences, such as the top-1 probability minus that
of the generated token~\cite{quevedo2024}, but to our knowledge none
supplies the differences between consecutive ranks. The contribution of individual ranks has been examined only
through dataset-level gradient attribution~\cite{shapiro2026halt}.

The margin between the two most probable outcomes is an established
confidence measure, used for example in active
learning~\cite{scheffer2001margin}.

\subsection{Gradient-Based Attribution}

Gradient-based attribution explains a prediction through the derivative
of the output with respect to each input. The simplest form uses the
gradient magnitude~\cite{simonyan2014deep}. Variants include
Gradient$\times$Input~\cite{shrikumar2017learning}, integrated
gradients~\cite{sundararajan2017integrated} and expected
gradients~\cite{erion2021expected}. Expected gradients average over
baselines drawn from a background set to estimate Shapley values, and
the SHAP library implements them as
GradientExplainer~\cite{lundberg2017shap}. All these methods measure
how the output responds to small or interpolated changes in an input,
which is not the same as how much the model needs that input. Some
saliency methods produce plausible maps that are insensitive to the
model's parameters~\cite{adebayo2018sanity}. Different explanation
methods also often disagree on the same
prediction~\cite{krishna2024disagreement}.

\subsection{Feature Importance with Dependent Features}

Permutation importance~\cite{breiman2001rf,fisher2019all} takes a
different approach. It measures the loss in performance when a feature
is replaced by values from other examples, so that the model can no
longer rely on its true value. When features are deterministically
related, both kinds of measure become harder to read. Attribution then
reflects the solution the model converged to rather than the
information in each feature~\cite{aas2021dependent,fisher2019all}.
Permuting one of a set of related features also creates inputs that
cannot occur in the
data~\cite{strobl2008conditional,hooker2021unrestricted}. Our feature
set has this property by construction (Section~\ref{sec:redundancy}),
so we use both kinds of measure and compare them.

\section{Methodology}
\label{sec:method}

\subsection{Data and Features}
\label{sec:data}

We use the 30,073 passages of the FAVA training
corpus~\cite{fava2024}. Hallucinations of six types are annotated in it
at span level: entity, relation, contradictory, invented, unverifiable
and subjective. ChatGPT and GPT-4 inserted these hallucinations into
Wikipedia-derived passages~\cite{fava2024}, and the annotation records
where each one was inserted and of which type. Entity and relation
hallucinations usually replace a single word, such as a name or date.
Contradictory ones state the opposite of a fact, and invented ones add
content that does not exist. Unverifiable and subjective ones add
claims that cannot be checked or that express opinion. We use the passages as released. We reconstruct the
hallucinated text from FAVA's annotation markup by keeping the
erroneous spans and discarding the corrections, and split it into
sentences with NLTK. A sentence receives a type label if it overlaps an
annotated span of that type, and the binary label if it overlaps any
span. This yields 164,029 sentences, 57.7\% of which contain a
hallucination.

Each passage is scored by
Llama~3.1~8B~Instruct~\cite{grattafiori2024llama3} under teacher
forcing. The text is fed to the model as given, and at every position
the model's distribution over the next token is recorded. The model
generates nothing itself. The token in the text is therefore not
necessarily the scoring model's most probable token. The mismatch
between what the model expected and what the text contains is the
signal that log-probability detectors are built to use.

At each token position, let $\ell_1 \ge \ell_2 \ge \dots \ge \ell_{20}$
denote the 20 largest log-probabilities, and let $c$ be the
log-probability of the token in the text. The 45 input features fall
into the five groups of Table~\ref{tab:groups}. The gap vector is
defined as
\begin{equation}
g_j = \ell_j - \ell_{j+1}, \qquad j = 1,\dots,19 ,
\end{equation}
so $g_1$ is the top-1/top-2 margin of the scoring model's distribution.
Larger values of $j$ describe the distribution at greater rank depth.
All gaps are non-negative. A large $g_1$ means that the model is
confident in a single candidate. Small gaps across several ranks mean
that probability is spread over many alternatives. Throughout, the
indices $k$ in $\ell_k$ and $j$ in $g_j$ denote \emph{rank positions}
in the sorted distribution, with position 1 the most probable
candidate.

\begin{figure}[!t]
\centering
\includegraphics[width=0.89\columnwidth]{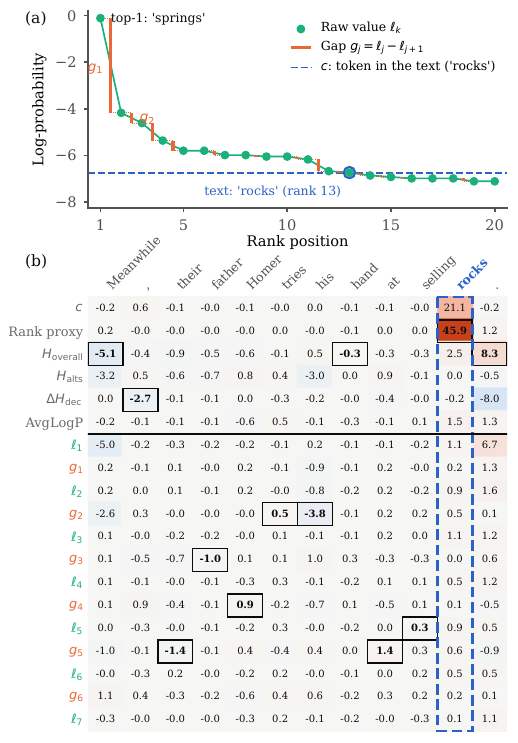}
\caption{Worked example for the sentence ``Meanwhile, their father
Homer tries his hand at selling rocks.'' (entity hallucination;
original word \emph{springs}). (a) Top-20 log-probabilities of the
scoring model at the hallucinated token, by rank position; green points
are the raw values $\ell_k$, orange segments the gaps
$g_j=\ell_j-\ell_{j+1}$, and the dashed line the log-probability $c$
of the token in the text. (b) Signed SHAP contribution
($\times10^{-3}$) at every token of the sentence (binary head) of $c$
and the engineered features (above the line) and of
$\ell_1,g_1,\dots,\ell_7$ (below); red pushes the prediction towards a
hallucination, blue away from it. The largest absolute contribution in
each column is in bold and boxed; the dashed column is the hallucinated
token.}
\label{fig:example}
\end{figure}

Fig.~\ref{fig:example} illustrates the features on a test sentence
with an entity hallucination: ``Meanwhile, their father Homer tries his
hand at selling rocks.'' The original text has \emph{springs} where the
hallucinated text has \emph{rocks}. Fig.~\ref{fig:example}(a) shows the
scoring model's top-20 distribution at the hallucinated token. The
model's preferred word is the original one, \emph{springs}, with
$\ell_1 = -0.11$ (probability 0.90). It is followed by a margin $g_1$
of about 4 nats. The word in the text, \emph{rocks}, has $c = -6.74$
and is only the 13th candidate. Below rank 2 the distribution is flat,
so most gaps are small.

The scoring model did not choose \emph{rocks}. Under teacher forcing it
only scores each candidate, and the word was written into the passage
when the hallucination was created. The word is unlikely but not
impossible: with probability $e^{-6.74}\approx 0.0012$, plain sampling
would produce it about once in 840 draws, so the model could make the
same error itself.

Fig.~\ref{fig:example}(b) shows how SHAP attributes the binary head's
prediction (probability 0.93) to individual features at every token. Each
column is a token and each row a feature. The six rows above the line
are $c$ and the engineered features, and the rows below interleave the
raw values and gaps of the first seven rank positions. Three points
stand out. First, at the hallucinated token the rank proxy
($+45.9$) and $c$ ($+21.1$; all values $\times10^{-3}$) contribute far
more than any raw value or gap. For this sentence, the main evidence is
thus that the word in the text lies far below the word the model
preferred. Second, the contributions are not confined to the
hallucinated token. At the full stop that follows it, $H_\text{overall}$
($+8.3$), $\Delta H_\text{dec}$ ($-8.0$) and $\ell_1$ ($+6.7$) all
contribute strongly, and $\ell_1$ there has the largest contribution of
any raw value or gap. Third, at the
hallucinated token the raw values $\ell_2,\dots,\ell_6$ contribute more
than the gaps at the same positions. This is the opposite of the
dataset-level pattern in Section~\ref{sec:gapsraw}. Single explanations
vary, and the dataset-level results average over many tokens and
sentences.

The five engineered features follow HALT~\cite{shapiro2026halt}.
$H_\text{overall}$ is the entropy of the renormalised top-20
distribution. It is high when many candidates are similarly likely.
$H_\text{alts}$ is the same entropy with the token in the text
excluded. It describes how the model spreads probability over the
alternatives to that token. The rank proxy is the 0-indexed position of
that token among the top 20, so it is 0 when the text agrees with the
model's first choice. $\Delta H_\text{dec}$ is the change from the
previous token position in the entropy of the two-way choice between
that token and its strongest competitor. It captures sudden changes in
how decisive the model is. AvgLogP is the mean of
$\ell_1,\dots,\ell_{20}$. In our implementation, a token outside the
top 20 receives a rank proxy of 0, the value for rank 1. This affects
0.9\% of tokens, mostly at the start of a sentence, at similar rates
with and without hallucinations (0.83\% and 1.01\%). The feature $c$
always holds the true log-probability.

\begin{table}[!t]
\centering
\caption{The 45 per-token input features}
\label{tab:groups}
\setlength{\tabcolsep}{4pt}
\begin{tabular}{lp{4.6cm}c}
\toprule
Group & Features & Count \\
\midrule
Chosen token & $c$ (\feat{chosen\_logprob}) & 1 \\
Engineered~\cite{shapiro2026halt} & $H_\text{overall}$, $H_\text{alts}$, rank proxy, $\Delta H_\text{dec}$, \mbox{AvgLogP} & 5 \\
Top-1 raw & $\ell_1$ & 1 \\
Raw, ranks 2--20 & $\ell_2,\dots,\ell_{20}$ & 19 \\
Gap vector & $g_1,\dots,g_{19}$ & 19 \\
\bottomrule
\end{tabular}
\end{table}

\subsection{Redundancy Between Feature Groups}
\label{sec:redundancy}

The gaps are a fixed linear transformation of the raw values, and the
transformation can be inverted:
\begin{equation}
\ell_k = \ell_1 - \sum_{j=1}^{k-1} g_j , \qquad k = 2,\dots,20 .
\label{eq:lin}
\end{equation}
For example, $\ell_3 = \ell_1 - g_1 - g_2$. This relation is
elementary, but it determines how the importance results can be read.
The sets $\{\ell_1, g_1,\dots,g_{19}\}$ and $\{\ell_1,\dots,\ell_{20}\}$
contain the same information. Counting AvgLogP, the mean of the
$\ell_k$, 20 of the 45 inputs are exact linear functions of the others.
Per-feature standardisation preserves these relations up to an affine
transformation, and the input weights of the first recurrent layer can
represent any of them. The model can therefore read the distribution
through the gaps, through the raw values or through a mixture of the
two. Consistent with this, 25-feature inputs that encode the
distribution only as gaps or only as raw values perform almost
identically. With the classifier below, they reach a test AUC of 0.9258
and 0.9254 (binary) and a macro-AUC of 0.8931 and 0.8941. Across six
recurrent architectures they differ by at most 0.0024. A difference in
importance between gaps and raw values therefore cannot mean that one
encoding is more informative. It can only reflect which encoding the
trained model has come to rely on.

\subsection{Classifier}

The detector is a two-layer bidirectional gated recurrent unit (GRU)
network with hidden size 128 (431,105 parameters for the binary model).
Its hidden states are averaged over the token positions of each
sentence, so every token contributes to the sentence-level prediction.
Two separate models are trained. One has a single sigmoid output for
the binary label, and the other has six sigmoid outputs, one per
hallucination type. Both use binary cross-entropy, summed over the six
outputs for the multi-label model.
Features are standardised using training-set statistics. The data are
split at the passage level into training (70\%), validation (15\%)
and test (15\%) sets, so no passage spans two sets. Models are trained with Adam
(learning rate $10^{-3}$, batch size 64) for up to 150 epochs with
early stopping on validation loss (patience 20), over five seeds.
Performance is measured by the area under the ROC curve (AUC). For the
multi-label model we use the macro-AUC, the mean AUC over the six
heads. The 45-feature model reaches a test AUC of $0.9265 \pm 0.0019$
on the binary task and a macro-AUC of $0.8952 \pm 0.0011$ on the six
types (mean $\pm$ population standard deviation over seeds).

\subsection{Feature Importance Measures}
\label{sec:measures}

We use two gradient-based measures and one permutation-based measure.
\emph{Gradient attribution} uses
$a_{f,t} = \partial \hat{y} / \partial x_{f,t}$, the derivative of the
head's output $\hat{y}$ with respect to feature $f$ at token position
$t$. It measures how strongly a small change in one feature would move
the prediction. We compute it for the binary head over 500 test
sentences, 250 with a hallucination and 250 without. \emph{SHAP
attribution} uses GradientExplainer~\cite{lundberg2017shap,erion2021expected}
with 100 training sentences as background and 200 test sentences as
the explained set. Both sets are drawn from sentences that contain a
hallucination. Here $a_{f,t}$ is the SHAP value of feature $f$ at token
$t$. It measures how much the feature moves the prediction away from
its average over the background sentences. Both measures operate on
standardised inputs. The importance of feature $f$ averages the
absolute attributions over the $T_n$ token positions of each sentence
and then over the $N$ explained sentences:
\begin{equation}
I_f = \frac{1}{N} \sum_{n=1}^{N} \frac{1}{T_n} \sum_{t=1}^{T_n}
\bigl| a^{(n)}_{f,t} \bigr| .
\label{eq:imp}
\end{equation}
A feature that pushes the prediction up in some places and down in
others therefore still counts as used.

For each head, features are ranked from 1 (largest mean attribution)
to 45. We call this a feature's \emph{importance rank}, to avoid
confusion with rank positions in the distribution. Ranks rather than
magnitudes are compared across heads, because the heads' base rates
differ. To summarise
rank depth, the gaps are grouped into four bands: the margin $g_1$, a
shallow band $g_2$--$g_7$, a middle band $g_8$--$g_{13}$ and a deep
band $g_{14}$--$g_{19}$. Each band is summarised by the mean importance
rank of its features.

The \emph{reference analysis} uses the best-scoring seed of each model:
binary seed 2 (AUC 0.9300) and multi-label seed 4 (macro-AUC 0.8965).
To test \emph{stability}, both attribution methods are repeated for all
five seeds on a fixed sentence sample shared by all seeds. On this
sample the reference rankings are reproduced with Spearman correlations
of 0.97 to 0.99 per head. We also report bootstrap 95\% confidence
intervals over the explained sentences (1000 resamples). Finally, we
repeat SHAP with a balanced explained set of 100 sentences with a
hallucination and 100 without.

\emph{Group permutation} asks a different question: how much does the
trained model lose when it can no longer use a group of features? For a
group $G$, let $\pi$ be a random permutation of all token positions in
the test set. Every position $t$ receives the values of the features in
$G$ from position $\pi(t)$, with the features of the group kept
together. The test AUC (binary) or macro-AUC (multi-label) is then
recomputed without retraining. The importance of the group is the drop
\begin{equation}
\Delta_G = \mathrm{AUC}(\mathcal{D}) - \mathrm{AUC}(\mathcal{D}^{\pi}_{G}) ,
\label{eq:perm}
\end{equation}
where $\mathcal{D}$ is the test set and $\mathcal{D}^{\pi}_{G}$ the
test set with $G$ shuffled. Shuffling a group as a block prevents the
model from recovering a shuffled feature from its unshuffled neighbours
in the same group. Each group is shuffled five times per model seed.
Results are averaged within seeds and reported as mean $\pm$ population
standard deviation over the five seeds. Table~\ref{tab:perm} lists the
groups.

To separate the overall level of the raw values from their shape, we
also use a \emph{level-matched} shuffle of $\ell_2,\dots,\ell_{20}$,
applied before standardisation. After the shuffle, the values at each
position are shifted by a constant so that their average equals the
original one:
\begin{equation}
\tilde{\ell}_k(t) = \ell_k(\pi(t)) + m(t) - m(\pi(t)), \qquad
m(t) = \frac{1}{19} \sum_{k=2}^{20} \ell_k(t) ,
\label{eq:level}
\end{equation}
for $k = 2,\dots,20$. The shuffled values keep the shape of position
$\pi(t)$ but the level of position $t$, so AvgLogP again matches the
raw values exactly. The individual values, however, need not lie below
$\ell_1$, and they no longer match the gaps.

\section{Results}
\label{sec:results}

\subsection{Attribution: Gaps Versus Raw Log-Probabilities}
\label{sec:gapsraw}

\begin{figure}[!t]
\centering
\includegraphics[width=\columnwidth]{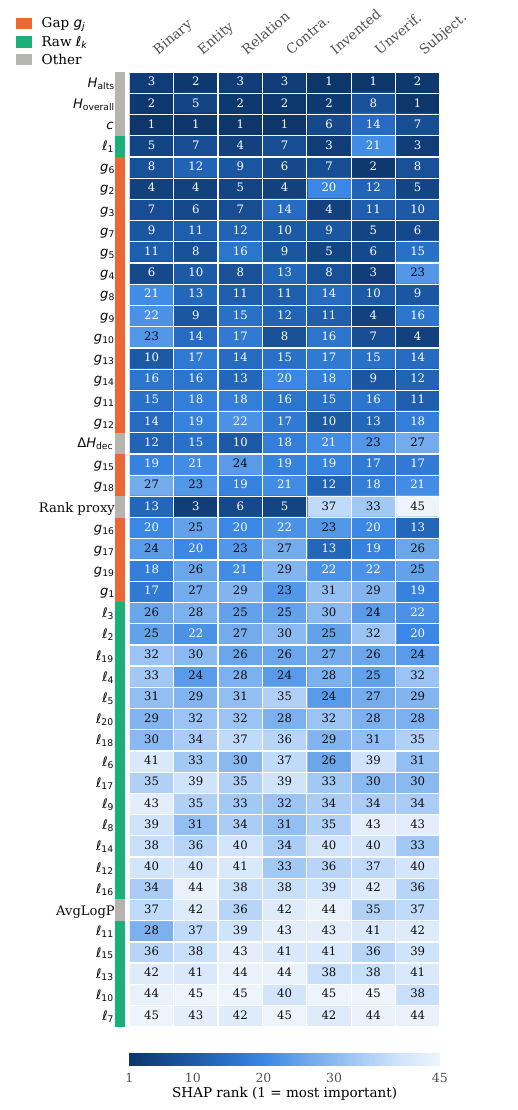}
\caption{SHAP importance rank (1 = most important, of 45) of each input
feature (rows) for the binary head and the six hallucination-type heads
(columns) in the reference analysis. Rows are sorted by mean importance
rank across heads, and the coloured strip marks the feature group. Here
$c$ is the log-probability of the token in the text, $\ell_k$ the
$k$-th largest log-probability and $g_j=\ell_j-\ell_{j+1}$ the gap
between rank positions $j$ and $j+1$. $H_\text{overall}$ and
$H_\text{alts}$ are the entropies of the top-20 distribution with and
without the token in the text, $\Delta H_\text{dec}$ is the change in
decision entropy from the previous token, the rank proxy is the
position of the token in the text among the top 20, and AvgLogP is the
mean of $\ell_1,\dots,\ell_{20}$ (Section~\ref{sec:data}).}
\label{fig:matrix}
\end{figure}

Fig.~\ref{fig:matrix} shows the SHAP importance rank of all 45 features
on each head in the reference analysis. Features are sorted by their
mean rank across heads, and the sorted order falls into three blocks.
The first four rows are $H_\text{alts}$, $H_\text{overall}$, $c$ and
$\ell_1$. The second block, at positions 5 to 25, contains the 19 gaps,
interleaved only with $\Delta H_\text{dec}$ and the rank proxy. The
third block, at positions 26 to 45, contains the raw values
$\ell_2,\dots,\ell_{20}$ and AvgLogP. Every gap has a better mean rank
than every raw value below rank 1. On each head the separation holds in
the median, though not for every feature. The median rank of the 19
gaps lies between 12 and 16, and that of $\ell_2,\dots,\ell_{20}$
between 34 and 36. Under SHAP, the model thus appears to read the shape
of the distribution below rank 1 through the gaps rather than through
the raw values.

Within each block, however, importance does not follow rank position.
One might expect the sorted rows to appear in rank order, but they do
not. Among the gaps, the
margin $g_1$ comes last (mean rank 25.0). The most important gap is
$g_6$ (7.4), ahead of $g_2$ (7.7) and $g_3$ (8.4). Without $g_1$,
importance does decline with depth overall: the Spearman correlation
between rank position and mean importance rank is 0.94. Yet on every
head, 7 to 9 of the 18 pairs of neighbouring gaps are out of order.
Among the raw values, rank position barely predicts importance
(Spearman 0.22 for $\ell_2,\dots,\ell_{20}$, and 0.00 to 0.41 on single
heads). $\ell_{19}$ and $\ell_{20}$ rank above $\ell_6,\dots,\ell_{18}$,
and $\ell_7$ and $\ell_{10}$ rank last. The gaps therefore follow depth
coarsely, with local exceptions that Section~\ref{sec:depth} examines by
band, while the raw values below rank 1 do not follow it at all. One
possible reason is that the raw values move almost in unison
(Section~\ref{sec:perm}), so attribution could be shared among them
regardless of position; we have not tested this.

\begin{figure}[!t]
\centering
\includegraphics[width=0.9\columnwidth]{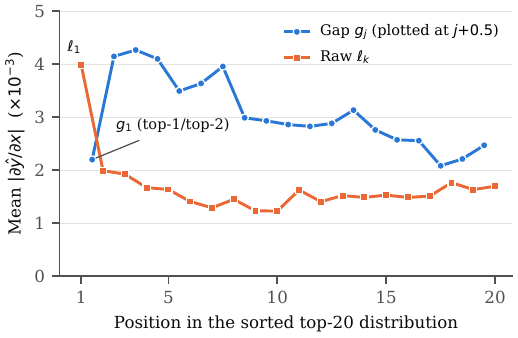}
\caption{Mean absolute gradient of the binary head's output for each
feature (reference model), by rank position. Each $\ell_k$ is plotted
at position $k$ and each gap $g_j$ halfway between positions $j$ and
$j+1$.}
\label{fig:grad}
\end{figure}

Gradient attribution for the binary head gives the same picture
(Fig.~\ref{fig:grad}). In the reference model, every gap receives more
attribution than every raw value at ranks 2 to 20. The per-feature mean
is $3.06\times10^{-3}$ for the gaps against $1.55\times10^{-3}$ for
$\ell_2,\dots,\ell_{20}$. The gradient and SHAP rankings of the 45
features agree closely (Spearman 0.97), which is partly expected since
both use the model's gradients.

The pattern is stable across seeds (Table~\ref{tab:seeds}). SHAP
rankings of different seeds correlate at 0.91 to 0.94 per head, and
gradient and SHAP rankings of the same binary model at 0.96 to 0.98.
The separation is not complete in every seed. The best raw value
reaches 15th to 18th on some seeds of three heads, and under gradients
every gap exceeds every raw value on two of five seeds. With a balanced
explained set, the median gap rank is 13 to 16 and the median raw rank
34 or 35 on every head. The result therefore does not depend on
explaining only sentences that contain a hallucination.

\begin{table}[!t]
\centering
\caption{Range of SHAP importance rank (of 45) across five seeds,
fixed sentence sample. Best of $\ell_2,\dots,\ell_{20}$: best rank of any
raw value below position 1; $\bar\rho$: mean pairwise Spearman
correlation between the seeds' rankings.}
\label{tab:seeds}
\setlength{\tabcolsep}{3.5pt}
\begin{tabular}{lccccc}
\toprule
Head & $g_1$ & $g_2$ & $\ell_1$ & Best of $\ell_2,\dots,\ell_{20}$ & $\bar\rho$ \\
\midrule
Binary        & 17--28 & 3--6  & 4      & 15--24 & 0.94 \\
Entity        & 20--29 & 3--4  & 7--11  & 16--24 & 0.92 \\
Relation      & 21--31 & 5--6  & 4      & 23--29 & 0.94 \\
Contradictory & 18--28 & 2--4  & 8--10  & 18--29 & 0.93 \\
Invented      & 26--31 & 4--20 & 3--4   & 24--30 & 0.91 \\
Unverifiable  & 26--31 & 13--20& 19--22 & 23--28 & 0.93 \\
Subjective    & 22--25 & 4--7  & 2--3   & 22--25 & 0.93 \\
\bottomrule
\end{tabular}
\end{table}

\subsection{Permutation: The Ordering Reverses}
\label{sec:perm}

Table~\ref{tab:perm} reports the drop in AUC when each feature group is
shuffled. Shuffling the raw values $\ell_2,\dots,\ell_{20}$ reduces
binary AUC by 0.081 and macro-AUC by 0.129. Shuffling the 19 gaps
reduces them by 0.051 and 0.065. On all six multi-label heads, the drop for the raw
values (0.091--0.183) exceeds the drop for the gaps (0.040--0.098).
Permutation therefore ranks the raw values above the gaps, the reverse
of gradient-based attribution.

At any single token position, however, the 19 raw values rise and fall
almost in unison. Over all token positions in the test set, the
correlation between two raw values averages 0.98. Between two gaps it
averages 0.01. The average of $\ell_2,\dots,\ell_{20}$ at a position
gives the overall level of the distribution there. This level varies
far more from position to position than the average of the gaps
(standard deviation 3.1 against 0.17 nats). Shuffling the raw values as
a block therefore mostly replaces the level at each position with the
level at another position.

The level-matched shuffle of Eq.~\eqref{eq:level} removes this change
in level and keeps only the change in shape. It reduces AUC by just
0.0007 on both models and on every hallucination-type head
(Table~\ref{tab:perm}), whereas the plain shuffle costs 0.081 and 0.129.
Almost all of the raw-value drop thus comes from the change in level.
Changing the shape through the gaps, in contrast, costs 0.051 and
0.065. Once the level is held fixed, permutation also ranks the gaps
above the raw values, in agreement with gradient-based attribution.

\begin{table}[!t]
\centering
\caption{Drop in test AUC (binary head) and macro-AUC (hallucination-type
heads) when one feature group is shuffled at test time; mean $\pm$ standard deviation
over five seeds; baselines 0.9265 and 0.8952. Level-matched:
Eq.~\eqref{eq:level}.}
\label{tab:perm}
\setlength{\tabcolsep}{4pt}
\begin{tabular}{lccc}
\toprule
Shuffled group & Size & $\Delta$AUC (binary) & $\Delta$macro-AUC \\
\midrule
Gaps $g_1,\dots,g_{19}$          & 19 & $0.0512 \pm 0.0030$ & $0.0650 \pm 0.0017$ \\
Raw $\ell_2,\dots,\ell_{20}$     & 19 & $0.0807 \pm 0.0047$ & $0.1288 \pm 0.0056$ \\
\quad level-matched              & 19 & $0.0007 \pm 0.0003$ & $0.0007 \pm 0.0002$ \\
Shallow gaps $g_2,\dots,g_7$     & 6  & $0.0248 \pm 0.0022$ & $0.0258 \pm 0.0008$ \\
Margin $g_1$                & 1  & $0.0005 \pm 0.0006$ & $0.0009 \pm 0.0003$ \\
Top-1 raw $\ell_1$          & 1  & $0.0079 \pm 0.0017$ & $0.0063 \pm 0.0007$ \\
Chosen token $c$            & 1  & $0.0893 \pm 0.0055$ & $0.0626 \pm 0.0035$ \\
\bottomrule
\end{tabular}
\end{table}

The six shallow gaps $g_2$--$g_7$ account for 40--48\% of the drop
caused by shuffling all 19 gaps (0.0248 of 0.0512 binary, 0.0258 of
0.0650 macro), consistent with their high attribution. Among single
features, shuffling $c$ reduces binary AUC by 0.089, more than
shuffling either group of 19 features. Shuffling $\ell_1$ reduces AUC
by 0.0079 and 0.0063. The drop for $g_1$ is close to zero: 0.0009 on
macro-AUC and 0.0005 on the binary head, where it is smaller than its
standard deviation (Section~\ref{sec:margin}).

\subsection{The Top-1 Value Versus the Top-1/Top-2 Margin}
\label{sec:margin}

The two features at rank position 1 behave in opposite ways. Under
SHAP, the top raw value $\ell_1$ ranks between 3rd and 7th of 45 on six
of the seven heads (21st on unverifiable). The margin $g_1$ ranks
between 17th and 31st and is the lowest-ranked gap by mean rank
(Fig.~\ref{fig:matrix}). The contrast holds under every measure. Across
seeds, $\ell_1$ ranks above $g_1$ on every head and seed
(Table~\ref{tab:seeds}). Under gradient attribution, $\ell_1$ is 8th of
45 and $g_1$ 24th in the reference model. Shuffling $\ell_1$ reduces
AUC by 0.0079 (binary) and 0.0063 (macro), against 0.0005 and 0.0009
for $g_1$ (Table~\ref{tab:perm}).

This matters because the margin is a common single-number measure of a
model's confidence (Section~\ref{sec:related}). The low weight does not
mean that the margin carries no signal. Averaged over a sentence, $g_1$
on its own separates sentences with and without a hallucination with an
AUC of 0.64. At the token level, it separates tokens inside
hallucinated spans from tokens in clean sentences with an AUC of 0.66,
on the spans that could be aligned to tokens. Both values are
comparable to those of $\ell_1$ (0.60 and 0.67). The information in
$g_1$ is, however, largely available from other inputs. A linear
regression on $\ell_1$, $H_\text{overall}$, $H_\text{alts}$,
$\Delta H_\text{dec}$ and AvgLogP predicts $g_1$ with $R^2 = 0.99$ on
test tokens, whereas the same features predict $g_2$ with
$R^2 = 0.61$. This overlap may explain the low weight, but not on its own:
$\ell_1$ is an exact linear function of the gaps and AvgLogP
($\ell_1 = \mathrm{AvgLogP} + \sum_{j}(20-j)\,g_j/20$), yet it ranks
highly. Possibly $g_1$ is predicted by highly ranked features ($\ell_1$
and the entropies), whereas recovering $\ell_1$ needs all 19 gaps and
the low-ranked AvgLogP. Testing this requires retraining, which we
leave to future work.

One natural explanation for the weight on $\ell_1$ is that the model
compares it with $c$. The difference $c - \ell_1$ measures how far the
word in the text falls below the model's preferred word. We find no
evidence for this. We shuffled $\ell_1$ and shifted $c$ by the same
amount, so that $c - \ell_1$ was unchanged. This reduces binary AUC by
0.015, more than shuffling $\ell_1$ alone (0.008), although the shift
also changes $c$ itself. In the same run, shuffling $\ell_1$ and $c$
together reduces it by 0.103, close to the sum of the separate drops
(0.008 and 0.090).
This suggests that the detector uses $\ell_1$ and $c$ as separate
signals. What $\ell_1$ contributes beyond the other features remains
open.

\subsection{Depth of Attribution by Hallucination Type}
\label{sec:depth}

Table~\ref{tab:bands} reports the mean SHAP rank of each band in the
reference analysis. Importance ranks are relative across all 45
features, so a head on which other features rank lower gives better
ranks to every gap. We therefore compare each head's middle band
$g_8$--$g_{13}$ with its own shallow band $g_2$--$g_7$. On the
subjective head the two are almost level (12.0 against 11.2). On every
other head, the middle band ranks 3.9 to 10.0 places lower. The fixed
sample shows the same pattern more clearly. On the subjective head the
middle band ranks above the shallow band: 10.0 [8.8, 11.7] against 14.0
[12.2, 15.3], with bootstrap 95\% confidence intervals in brackets. The
subjective head's attribution therefore extends further down the
distribution than that of the other heads.

The unverifiable head behaves differently. Its middle band has the best
mean rank of any head (10.8, against 12.0 to 17.5), but so does its
shallow band (6.5, against 7.5 to 11.2). The difference between the two
(4.3) is similar to that on the contradictory and invented heads (3.9
and 5.0). On this head, several features that rank high
elsewhere rank low, including $\ell_1$ (21st, against 3rd to 7th on
the other heads), $c$ (14th, against 1st to 7th) and $H_\text{overall}$
(8th, against 1st to 5th). Because ranks are relative, every gap moves up. The
unverifiable head thus ranks the gaps higher at every depth, rather
than favouring the deeper ones. Permutation is consistent with greater
reliance on the gaps in both heads. Shuffling the gaps reduces AUC most
for unverifiable (0.098) and subjective (0.084), against 0.040--0.061
for the other four types.

\begin{table}[!t]
\centering
\caption{Mean SHAP importance rank (of 45) of the gaps in each depth
band, reference analysis; e.g.\ $g_{2\text{--}7}$ is the mean over $g_2$
to $g_7$. Top gap: highest-ranked gap (its rank in brackets). Span:
median length of the hallucinated span in words (n/a for the binary
head, which covers all six types).}
\label{tab:bands}
\setlength{\tabcolsep}{3.5pt}
\begin{tabular}{lcccccc}
\toprule
Head & $g_1$ & $g_{2\text{--}7}$ & $g_{8\text{--}13}$ & $g_{14\text{--}19}$ & Top gap & Span \\
\midrule
Binary & 17 & 7.5 & 17.5 & 20.7 & $g_{2}$ (4) & n/a \\
Entity & 27 & 8.5 & 15.0 & 21.8 & $g_{2}$ (4) & 1 \\
Relation & 29 & 9.5 & 16.2 & 20.0 & $g_{2}$ (5) & 1 \\
Contradictory & 23 & 9.3 & 13.2 & 23.0 & $g_{2}$ (4) & 15 \\
Invented & 31 & 8.8 & 13.8 & 17.8 & $g_{3}$ (4) & 19 \\
Unverifiable & 29 & 6.5 & 10.8 & 17.5 & $g_{6}$ (2) & 14 \\
Subjective & 19 & 11.2 & 12.0 & 19.0 & $g_{10}$ (4) & 13 \\
\bottomrule
\end{tabular}
\end{table}

The subjective pattern is not explained by span length. Contradictory
and invented hallucinations span 15 and 19 words, as long as subjective
ones (13). Yet their heads rank the middle band well below the shallow
band, like those for single-word entity and relation hallucinations.
Our features do not show what distinguishes subjective hallucinations
from the other types, and this question needs further research.

\section{Discussion}
\label{sec:discussion}

\subsection{Interpreting the Disagreement}
\label{sec:reading}

The two measures answer different questions. Gradient-based measures
ask how the output responds when one input changes with everything else
held fixed, and in this sense the model is more sensitive to the gaps.
Permutation asks what happens when an input is replaced by values from
unrelated tokens. Because the raw values move together, shuffling them
mainly moves the whole block to the level of another position. This
contradicts $\ell_1$ and AvgLogP, which together fix that level
exactly, as well as the entropies. The level-matched shuffle shows that
the detector reacts to this change in level. It tolerates the remaining
mismatch between the raw values and the gaps, which still carry the
true shape. The plain shuffle therefore measures how
strongly the output depends on the raw values agreeing with the rest of
the input. The reversal between the two measures is largely a property
of the perturbation.

Taken together, the measures are consistent. Both indicate that the
model reads the shape of the distribution below rank 1 mainly through
the gaps, and the raw values matter under permutation mainly through
their overall level. For attribution analyses, the lesson is that a
gradient-based ranking and a plain permutation ranking can point in
opposite directions when inputs are redundant and strongly correlated. This
is relevant to the Gradient$\times$Input analysis of Shapiro et
al.~\cite{shapiro2026halt}, which found mid-rank raw log-probabilities
more important than the top-1 value. In our detector, when the
differences are supplied explicitly, gradient-based attribution gives
that mid-rank importance to the gaps instead. Whether the same holds for
HALT itself would need to be tested.

\subsection{Limitations}

The SHAP explanations in the reference analysis cover only sentences
that contain a hallucination, although the balanced set agrees. These sentences were not selected by
hallucination type, so each type head is also explained on sentences
that contain only other types. Permuting one of two dependent
representations produces inputs outside the data
distribution~\cite{hooker2021unrestricted}. Its drops therefore measure
dependence on consistent inputs rather than information content, and
the level-matched shuffle reduces this problem without removing it.
Its small effect shows that the detector does not need the
shape of the raw values while the gaps are intact. It does not show
that this shape carries no information. The hallucinations in the corpus were inserted by one family of models and
scored by another. Whether the same profile holds for hallucinations
that a model makes in its own generations is unknown. The analysis
covers one scoring model, one dataset and one architecture. Because the
log-probability signal depends on the calibration of the scoring
model~\cite{shapiro2026halt}, the profile may differ for other models.
Both gradient-based measures are subject to the general limitations of
post hoc explanation~\cite{adebayo2018sanity,krishna2024disagreement}.

\section{Conclusion}

This paper introduced the gap vector, the differences between the
log-probabilities of consecutive ranks, as an input for
log-probability hallucination detectors. It matches the accuracy of raw
log-probabilities and makes the shape of the distribution an explicit
input. We analysed, by rank position, a detector that receives both
encodings of the top-20 distribution of Llama~3.1~8B~Instruct.

Three findings emerge. First, gradient-based attribution favours the
gaps over the raw log-probabilities below rank 1 across heads and
seeds, while a plain permutation reverses this ordering. The reversal
comes from the overall level of the raw values: a shuffle that keeps
the level costs only 0.0007 AUC, and both measures then favour the
gaps. Second, all measures rank the top-1 log-probability above the
top-1/top-2 margin. The margin receives little weight even though it is
informative on its own, and the other inputs predict it with
$R^2 = 0.99$. Third, the subjective head's attribution extends deeper
into the distribution than that of the other heads, and the
unverifiable head ranks the gaps higher at every depth. Within the gaps
and within the raw values, importance does not strictly follow rank
position.

Attribution analyses of such detectors should report a
perturbation-based measure alongside gradient-based attribution, and
perturbations of correlated inputs should preserve their overall level.
Future work should retrain the detector without the margin and with
truncated distributions~\cite{hooker2019benchmark}, and apply conditional
permutation~\cite{strobl2008conditional}. A non-redundant encoding of
level and shape, or perturbations that recompute all dependent features
consistently, would test the level-matched result more directly. The
analysis should also be repeated for other scoring models, for which
the profile may differ. Since our analysis
averages over tokens, a natural next step is to explain predictions
token by token and test whether the most important tokens coincide with
the annotated hallucinated spans, which Fig.~\ref{fig:example}(b) shows
is not trivial. Comparing SHAP with a perturbation-based local
explainer such as LIME~\cite{ribeiro2016lime} would show whether such
token-level explanations agree across methods.

\section*{Acknowledgment}
This work has been funded by the European Union under the ELOQUENCE project (Grant Agreement No. 101135916). Views and opinions expressed are however those of the authors only and do not necessarily reflect those of the European Union or the European Commission. Neither the European Union nor the granting authority can be held responsible for them.

\end{document}